\documentclass{article}

\usepackage{amsthm}
\usepackage{xspace}
\usepackage{comment}
\usepackage{threeparttable}
\usepackage{multirow}
\theoremstyle{definition}

\usepackage{xcolor}
\usepackage{graphicx}
\usepackage{booktabs}
\usepackage{multirow}
\usepackage{makecell}
\usepackage{amsmath}
\usepackage{enumitem}
\usepackage{caption}
\usepackage{amssymb} %
\usepackage{makecell}
\usepackage{pifont}
\usepackage{xcolor}
\usepackage{colortbl}
\usepackage{subcaption}
\newcommand{\cmark}{\ding{51}}
\newcommand{\xmark}{\ding{55}}
\definecolor{baselinegray}{gray}{0.92}

\newcommand{\shortsectionBf}[1]{\vspace{2pt}
\noindent {\bf #1}}

\def\eg{{e.g.},~}

\newcommand{\system}{UNVEIL\xspace}

\newcommand{\secref}[1]{Sec.~\ref{#1}}
\newcommand{\appref}[1]{App.~\ref{#1}}
\newcommand{\figref}[1]{Fig.~\ref{#1}}
\newcommand{\tabref}[1]{Tab.~\ref{#1}}
\newcommand{\equref}[1]{Eq.~\eqref{#1}}

\PassOptionsToPackage{numbers,sort}{natbib}
\usepackage[main, final]{neurips_2026}

\usepackage[utf8]{inputenc} %
\usepackage[T1]{fontenc}    %
\usepackage[colorlinks=true,bookmarks=false]{hyperref}       %
\usepackage{url}            %
\usepackage{booktabs}       %
\usepackage{amsfonts}       %
\usepackage{nicefrac}       %
\usepackage{microtype}      %
\usepackage{xcolor}         %
\definecolor{unveilblue}{RGB}{13, 64, 166}
\definecolor{unveilgreen}{RGB}{13, 115, 51}
\hypersetup{linkcolor=unveilblue, citecolor=unveilgreen, urlcolor=unveilblue}
\title{Who Moved the Robot? Humanoid Datasets Remember Their Operators}

\author{
 Sihat Afnan, Unnat Jain\thanks{Equal Advising.}\hphantom{$^*$}, Habiba Farrukh\footnotemark[1] \\
 University of California, Irvine \\
 \texttt{\{sihata, unnatj, habibaf\}@uci.edu}
}

\begin{document}

\maketitle
\setcounter{footnote}{0}

\begin{abstract}
Human-to-humanoid motion retargeting is the central operation in teleoperation
data collection: it projects operator demonstrations onto a shared robot
skeleton, discarding body-shape parameters, to produce training data for
whole-body controllers and foundation models. 
We report a surprising property of this transform: \textbf{operator movement
dynamics survive retargeting}.
On BONES-SEED (522 operators, 142K sequences), retargeted Unitree G1
trajectories support gender classification at 96.0\% and operator
re-identification at 97.2\% Top-1; on \emph{operators never seen during
training}, gender holds at 83.4\% and age, height, and weight regress with
median absolute error of $2.1$\,yr, $3.9$\,cm, and $5.3$\,kg.
We introduce \system, a spatiotemporal graph convolutional
network to measure and interpret this leakage.
The leakage is rooted in operator-specific motion dynamics, including joint velocities and ranges of motion, and persists across activities and retargeting implementations.
We take initial steps toward mitigating this leakage through
anonymization and examine its implications for data sharing
and operator-invariant policy learning.
Project website: \url{https://unveil-humanoid-operators.github.io/}.
\end{abstract}

\section{Introduction}
\begin{figure}[h]
    \centering
    \includegraphics[width=\linewidth, trim = 0 0 0 0]{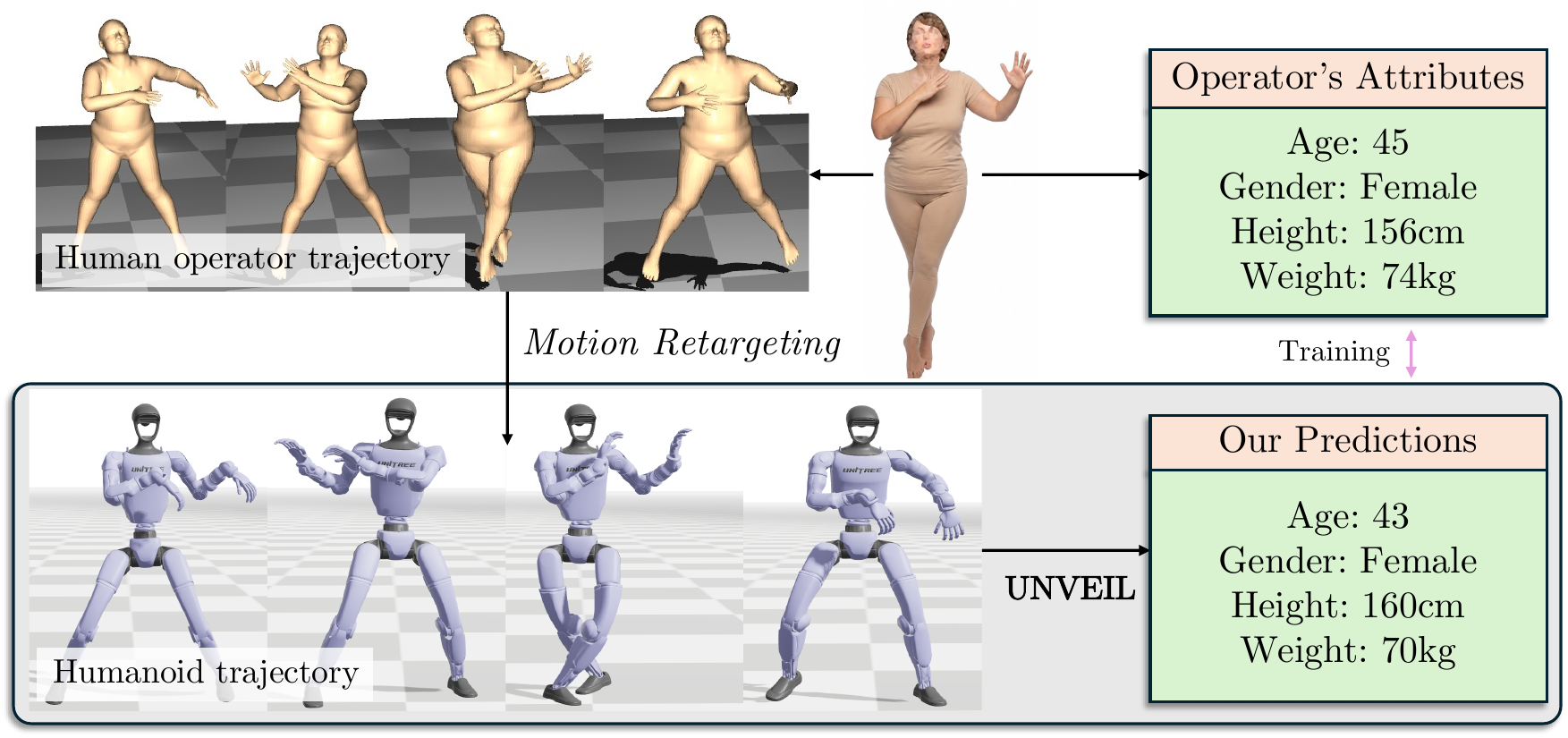}
    \caption{\textbf{Humanoid datasets remember their operators.} Retargeting maps each operator onto the same robot skeleton (Unitree G1), discarding body-shape parameters. Retargeting targets joint configuration, not the dynamics of how joints move over time: features of operator movement dynamics persist in the retargeted humanoid trajectories despite body morphology being removed. \system recovers operator attributes (gender, age, height, weight, and identity) directly from those trajectories, without access to the original human motion.}
    \label{fig:teaser}
\end{figure}

Humanoid robot learning is scaling.
Our community has built whole-body teleoperation systems that transfer operator motion to humanoids in real time~\cite{ben2024homie, cheng2024opentv,fu2024humanplus,he2024omnih2o,ze2025twist}, shown that training motion-tracking controllers on motion capture data improves consistently with data volume and compute~\cite{araujo2025gmr, luo2025sonic,ze2025twist}, and is now assembling large shared datasets as training infrastructure for humanoid policies and foundation models.

\textbf{Motion retargeting} is the operation at the center of humanoid data collection.
Because a human body and a humanoid like the Unitree G1 differ in morphology and joint count, an operator's motion cannot be executed on the robot directly.
Retargeting solves for the robot's joint configuration at each frame by minimizing positional error at a set of shared landmarks (head, hands, feet, torso), subject to joint limits~\cite{araujo2025gmr, he2024h2o,ze2025twist}.
This discards body-shape parameters entirely: limb proportions, mass distribution, and limb lengths are stripped away, and every operator's motion is projected onto the same robot joint space regardless of their physique (\figref{fig:teaser}).
Crucially, retargeting targets joint configuration, not the dynamics of how joints move over time.
Operator movement dynamics shaped by the operator's physiology and motor habits survive retargeting largely intact.
The resulting G1 trajectory describes the robot's motion, not the person who produced it; retargeting was designed as a one-way transform.
We show it is not entirely one-way. The transform \textit{remembers} its operators: \textbf{retargeting removes body morphology yet preserves operator movement dynamics}, and those dynamics are recoverable from the retargeted trajectories alone.
Our~\href{https://unveil-humanoid-operators.github.io/#demo}{project website} shows a human operator's motion and the corresponding retargeted G1 trajectory.

To measure what survives retargeting, we introduce \system, a spatiotemporal GCN that encodes position, velocity, and acceleration per joint, models inter-joint dependencies through two hierarchies (intra-limb, limb-torso), and predicts operator attributes from retargeted G1 trajectories.
In this sense, \system operationalizes a tractable and revealing form of \textit{inversion}: recovering operator identity and physique attributes directly from retargeted trajectories, without access to the original human motion.
We validate this on BONES-SEED~\cite{bonesseed2025}: 142{,}220 sequences from 522 operators across locomotion, manipulation, dance, and everyday activities, retargeted onto the Unitree G1 with per-operator demographic metadata.
On held-out demonstrations from operators seen during training, \system achieves 96.0\% gender classification and 97.2\% Top-1 operator re-identification (${\sim}400{\times}$ above chance).
On operators the model has \emph{never encountered before}, gender classification holds at $83.4\%$ (+33~pp above chance) and age, height, and weight regress with a median absolute error of $2.1$\,yr, $3.9$\,cm, and $5.3$\,kg, respectively.

The effect has emergent, biomechanically interpretable structure: joint velocity profiles, ranges of motion, and limb coordination patterns encoding the operator's build survive retargeting and leave consistent traces in the retargeted trajectories.
Partial correlation analysis (which isolates each attribute's contribution after accounting for the others) confirms these are genuine independent signals: older operators produce less trunk rotation across every activity category; taller operators consistently cover less root distance. This establishes the leakage as a structural property of the retargeting transformation rather than a dataset artifact. Our~\href{https://unveil-humanoid-operators.github.io/#interpretable}{project website} shows examples of these interpretable features and the statistical evidence behind them.

As teleoperation datasets scale and retargeted trajectories become shared
training infrastructure, understanding what they retain about the operators matters both scientifically and practically, for data sharing practices and for the operator-invariance of learned policies. 
 
Our contributions are:
\textbf{(1)}~we identify and characterize operator movement signature
leakage in retargeted humanoid trajectories, a previously unexamined
property of human-to-humanoid teleoperation, across six inference tasks,
522 operators, and three retargeting implementations
(\secref{sec:experiments});
\textbf{(2)}~we introduce \system, a skeleton-aware spatiotemporal GCN that
substantially exceeds random and architectural baselines on all tasks, with
ablation and partial-correlation analysis grounding the leakage in
interpretable, task-invariant motion features (\secref{sec:method});
\textbf{(3)}~we take steps toward operator anonymization and outline open problems in privacy-aware
dataset curation and operator-invariant policy learning, establishing a structure and baseline for future
work in our community (\secref{sec:experiments}).

\section{Related Work}
\label{rel-work}

\textbf{Humanoid teleoperation and retargeting.}
Teleoperation systems that transfer full-body operator motion to humanoids in real time~\cite{araujo2025gmr,ben2024homie,cheng2024express,cheng2024opentv,fu2024humanplus,yang2025omniretarget,yoon2025spatio-temporal-retargeting} rely on retargeting pipelines that project human motion onto the robot's joint space~\cite{araujo2025gmr,he2024omnih2o,he2024h2o,ze2025twist}.
SONIC~\cite{luo2025sonic} shows that controllers trained on such retargeted data scale favorably with data volume and compute, motivating large shared corpora of retargeted trajectories as humanoid training resources.
BONES-SEED~\cite{bonesseed2025}, the motion-capture corpus central to SONIC's training pipeline, pairs retargeted G1 trajectories with per-operator demographic metadata, making operator attribute inference from retargeted data tractable at scale.
That retargeting discards body-shape parameters is well understood; what it preserves about operator movement has not been studied.
We study that question.

\textbf{Skeletal motion understanding.}
Spatiotemporal GCNs are the standard architecture for motion understanding from joint sequences, from ST-GCN~\cite{stgcn} and adaptive two-stream variants~\cite{shi2019twostream} to more recent work with learned multi-scale graph structures~\cite{chen2021channel,chi2022infogcn,dsgcn,lee2023hdgcn,msg3d}.
The same family has been applied to person re-identification from skeleton data~\cite{moon2023anonymization,teepe2021gaitgraph}, shifting the objective from action classification to performer identification.
Unlike prior work in this family, \system operates on robot-space trajectories rather than human motion, with its graph defined over the robot's kinematic groups and its task being operator attribute recovery rather than action classification.
The robot's kinematic tree differs from a human body skeleton in topology and the semantics of each degree of freedom, motivating a graph structure built from the robot's morphology.
The learned joint features and limb-torso and intra-limb hierarchical spatial graph design are specific to the retargeting setting: body shape is stripped but movement dynamics survive, and operator-specific information lives in these dynamics, not in body configuration.

\textbf{Operator movement signatures in human motion.}
Human motion is biometrically rich: skeleton sequences leak re-identifiable identity and demographic attributes in action-recognition settings~\cite{carr2023linkage,moon2023anonymization,teepe2021gaitgraph}, and in XR environments users can be re-identified from head and hand motion alone~\cite{nair_usenix,nair2023incognito, pfeuffer2019behavioral, tricomi2023headset}.
Retargeting is not merely a change of representation: it clips kinematics to the robot's feasible joint range and maps every operator's motion to the same joint space regardless of physique, making the persistence of operator signatures a non-trivial finding.
Orthogonal to our focus, prior work has responded with anonymization methods operating on human-space motion directly: adversarial perturbation of joint sequences~\cite{moon2023anonymization} and retargeting onto dummy skeletons~\cite{carr2024pmr}.
Whether these signatures survive retargeting onto a robot morphology has not been studied.
We show that operator movement signatures do survive retargeting, and that the leakage is structural: it holds across activity types, persists for operators never seen during training, and reflects interpretable patterns in joint velocity and coordination timing.

\textbf{Toward operator-invariant robot learning.}
Complementing scaling efforts that have assembled large retargeted datasets for humanoid learning~\cite{fu2024mobilealoha,luo2025sonic, openxembodiment2024}, our work raises a question those efforts leave open: whether demonstrator characteristics propagate into trained policies, with implications for generalization and responsible data sharing~\cite{rigaki2023survey}.
If policies trained on retargeted demonstrations learn to rely on operator-specific motion cues, their behavior may not transfer cleanly to new operators or to deployment without a fixed human partner.
We characterize this leakage and provide a baseline for operator-invariant policy learning and data curation.

\section{\system}
\label{sec:method}

\begin{figure}[t]
    \centering
    \includegraphics[width=\linewidth, trim = 0 0 0 0]{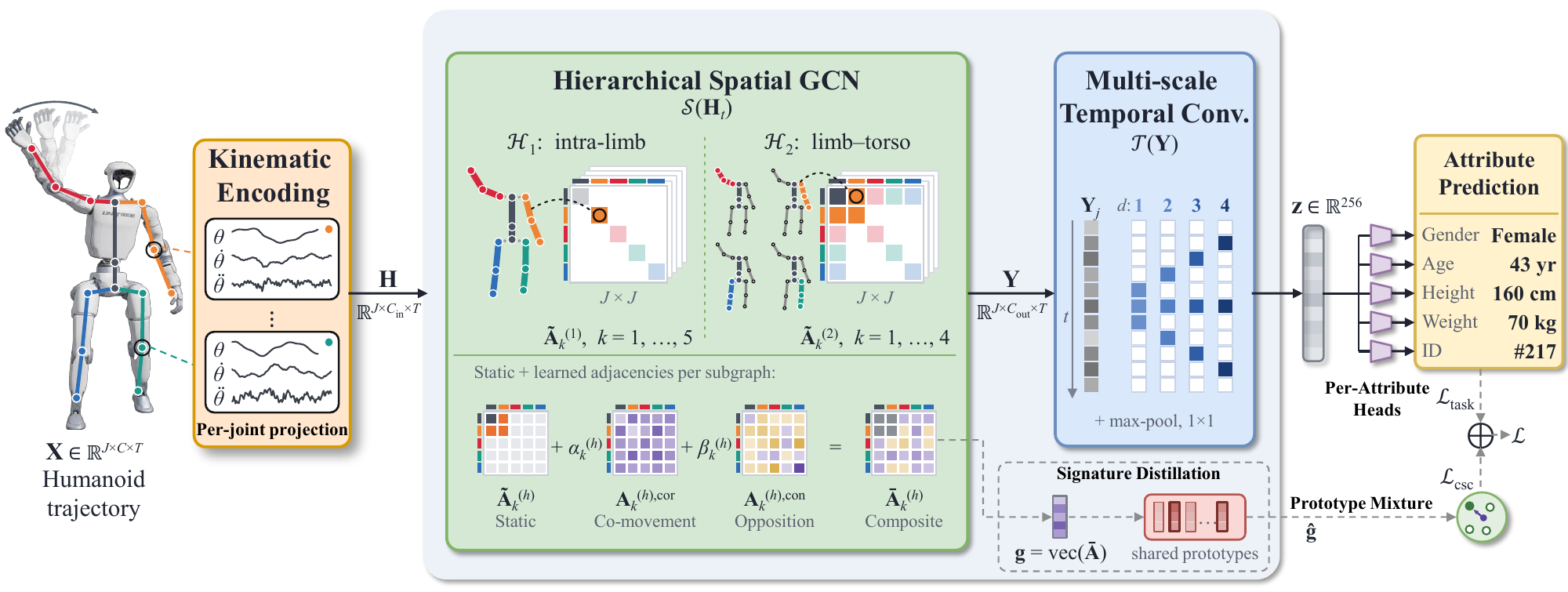}
    \caption{\textbf{\system overview.} \system predicts operator attributes by first encoding each humanoid trajectory $\mathbf{X}$ into per-joint motion features $\mathbf{H}$. A hierarchical spatial GCN then propagates these features within each limb ($\mathcal{H}_1$) and between each limb and the torso ($\mathcal{H}_2$), using a static adjacency together with learned co-movement and opposition adjacencies in each subgraph. The resulting per-frame features $\mathbf{Y}$ are aggregated by a multi-scale temporal convolution into a trajectory embedding $\mathbf{z}$, which per-attribute heads, supervised by $\mathcal{L}_{\mathrm{task}}$, decode into operator attributes. In parallel, $\mathcal{L}_{\mathrm{csc}}$ distills the learned adjacencies into shared prototypes that capture operator-consistent coordination.}
    \label{fig:overview}
\end{figure}

We propose \system, a spatiotemporal GCN that recovers operator attributes (age, gender, height, weight, identity) from a retargeted humanoid trajectory (\figref{fig:overview}).
Operator signatures reside in joint coordination, so \system lifts raw joint states into motion-rich per-joint embeddings (\secref{sec:kinematic-encoding}) and models coordination at two spatial scales: fine-grained intra-limb coupling and coarser limb-torso coupling (\secref{sec:spatial}).
Signatures also span multiple temporal scales, from short bursts of joint activity to slow trajectory-wide trends, so a multi-scale temporal convolution aggregates the per-frame spatial features into a trajectory embedding $\mathbf{z}$ (\secref{sec:temporal}).
A prototype reconstruction network distills the learned coordination into an operator-consistent signature, supervised by a contrastive loss; task-specific heads then decode $\mathbf{z}$ into attributes (\secref{sec:architecture}).

\subsection{Kinematic Encoding}
\label{sec:kinematic-encoding}
We model the humanoid as a kinematic graph $\mathcal{G} = (\mathcal{V}, \mathcal{E})$, where $\mathcal{V}$ is the set of $J = |\mathcal{V}|$ joints and $\mathcal{E}$ connects every joint pair mechanically linked by a rigid body segment.
A retargeted trajectory is a sequence of joint configurations $\mathbf{X} = (\mathbf{X}_1, \ldots, \mathbf{X}_T)$, $\mathbf{X}_t \in \mathbb{R}^{J \times C}$, where $C$ is the number of DoF per joint (\eg $C{=}1$ for the elbow, $C{=}3$ for the shoulder).
We partition $\mathcal{V}$ into five groups: torso $\mathcal{V}_{\mathrm{T}}$, left arm $\mathcal{V}_{\mathrm{LA}}$, right arm $\mathcal{V}_{\mathrm{RA}}$, left leg $\mathcal{V}_{\mathrm{LL}}$, and right leg $\mathcal{V}_{\mathrm{RL}}$, corresponding to the kinematic subgraphs in \secref{sec:spatial}.
Operator attributes are expressed in how joints move, not where they are: two operators reaching the same target arrive at nearly identical terminal configurations, yet differ in the velocity and acceleration profiles along the way.
For each joint we compute velocity and acceleration as first and
second-order frame differences of its raw DoF values. A learned per-joint
projection~\cite{protogcn, duan2022pyskl} maps these position, velocity
and acceleration values to a $C_{\mathrm{in}}$ dimensional feature,
giving $\mathbf{H} \in \mathbb{R}^{J \times C_{\mathrm{in}} \times T}$;
the spatial stage then models joint coordination from these embeddings,
and the temporal stage captures how coordinated features evolve across
frames.

\subsection{Hierarchical Spatial Graph Convolution}
\label{sec:spatial}
$\mathbf{H}$ describes each joint independently and does not yet model interactions between joints.
Prior spatiotemporal GCNs for skeleton-based motion understanding use a single full-body adjacency at one scale~\cite{stgcn, dsgcn,zhang2020sgn,msg3d}; even data-adaptive variants~\cite{chen2021channel} keep one graph spanning the whole skeleton.
Operator signatures, however, are distributed across scales.
Adjusting a grip engages only elbow and wrist dynamics within a single arm, whereas reaching across a table also requires the torso to rotate and lean; a single full-body adjacency cannot distinguish these scales.
We therefore fix the graph to the robot morphology and decompose $\mathcal{G}$ into a multi-relational set of kinematic subgraphs, each restricting feature propagation to one scale under its own learnable projection (\figref{fig:overview}, center).

\shortsectionBf{Intra-limb hierarchy.}
Fine-grained motions (\eg waving) involve coordination between joints within a single limb.
Five intra-limb subgraphs $\mathcal{H}_1 = \{\mathcal{G}^{(1)}_k\}_{k=1}^{5}$ (one per body group: torso and four limbs) each contain only the joints and edges within body group $k$, so graph convolution propagates within the group and remains isolated from all others.

\shortsectionBf{Limb-torso hierarchy.}
Larger motions, such as reaching forward to grasp an object, require the limb and the torso to move together, since the torso must rotate or lean to extend the limb's effective range.
Four limb-torso subgraphs $\mathcal{H}_2 = \{\mathcal{G}^{(2)}_k\}_{k=1}^{4}$, $k \in \{\mathrm{LA}, \mathrm{RA}, \mathrm{LL}, \mathrm{RL}\}$, each join limb $k$'s joints with the torso (the shared hub) via the proximal connecting edge; graph convolution propagates between limb $k$ and the torso while remaining isolated from the other limbs.

\shortsectionBf{Adjacency construction.}
As shown in \figref{fig:overview} (center), each subgraph $\mathcal{G}^{(h)}_k$ is ultimately represented by three $J{\times}J$ adjacency matrices: one static and two learned.
For each subgraph, we form a binary $J{\times}J$ adjacency $\mathbf{A}^{(h)}_k$: entries are $1$ for connected joint pairs and self-loops within the subgraph, $0$ elsewhere (non-member joints have all-zero rows and are not updated). Symmetric normalization $\tilde{\mathbf{A}}^{(h)}_k = D^{-1/2}\mathbf{A}^{(h)}_k D^{-1/2}$~\citep{kipf2017gcn} prevents high-degree joints from dominating aggregation; $\tilde{\mathbf{A}}^{(h)}_k$ encodes only the subgraph's fixed skeletal connectivity.
Operator signatures, however, are encoded in how joints move relative to one another: during a kick the hand and the knee swing forward despite no physical link, while writing engages one hand and leaves the other still.
We therefore augment $\tilde{\mathbf{A}}^{(h)}_k$ with two data-dependent terms~\cite{protogcn}: a \emph{correlation adjacency} $\mathbf{A}^{(h),\mathrm{cor}}_k$ for positive joint coupling, and a \emph{contrast adjacency} $\mathbf{A}^{(h),\mathrm{con}}_k$ for negative coupling.
Both are computed by projecting per-frame features into query and key streams and then time-averaging over the full trajectory before forming joint-pair scores (details in \appref{sec:app-training}); as a result $\mathbf{A}^{(h),\mathrm{cor}}_k$ and $\mathbf{A}^{(h),\mathrm{con}}_k$ are trajectory-specific: the same learned adjacency is shared across all frames in \equref{eq:spatial}, capturing the operator's coordination style over the full motion rather than a single instant.
They are combined with the static adjacency under learnable scales $\alpha^{(h)}_k$ and $\beta^{(h)}_k$:
\begin{equation}
\text{Composite Adjacency:}\quad\bar{\mathbf{A}}^{(h)}_k \;=\; \underbrace{\tilde{\mathbf{A}}^{(h)}_k}_{\text{static skeleton}} \;+\; \underbrace{\alpha^{(h)}_k\, \mathbf{A}^{(h),\mathrm{cor}}_k}_{\text{co-movement}} \;+\; \underbrace{\beta^{(h)}_k\, \mathbf{A}^{(h),\mathrm{con}}_k}_{\text{opposition}} .
\label{eq:mte}
\end{equation}
 
\shortsectionBf{Graph convolution layer.}
Each of the nine subgraphs carries its own projection $\mathbf{W}^{(h)}_k \in \mathbb{R}^{C_{\mathrm{in}} \times C_{\mathrm{out}}}$, so the same joint is transformed differently at each scale.
The spatial graph convolution on per-frame features $\mathbf{H}_t \in \mathbb{R}^{J \times C_{\mathrm{in}}}$ is:
\begin{equation}
\text{Spatial GCN:}\quad\mathcal{S}(\mathbf{H}_t) = \sigma\!\left( \sum_{k=1}^{5} \bar{\mathbf{A}}^{(1)}_k \mathbf{H}_t \mathbf{W}^{(1)}_k \;+\; \sum_{k=1}^{4} \bar{\mathbf{A}}^{(2)}_k \mathbf{H}_t \mathbf{W}^{(2)}_k \right),
\label{eq:spatial}
\end{equation}
where $h{=}1$ sums over the intra-limb subgraphs $\mathcal{H}_1$ and $h{=}2$ over the limb-torso subgraphs $\mathcal{H}_2$.

\shortsectionBf{Operator signature distillation.}
$\bar{\mathbf{A}}^{(h)}_k$ encodes both the operator's consistent coordination style and action-specific motion that varies with each task.
We distill the operator-consistent component using a \emph{signature bank} of
$n_p$ learnable prototypes, shared templates of joint coordination that recur
across trajectories, learned jointly with the
network~\cite{protogcn,lee2023unsupervised,snell2017prototypical,yang2020prototype,yang2018robust}
(\figref{fig:overview}, bottom). Each entry of $\bar{\mathbf{A}}^{(h)}_k$
describes the coordination between one pair of joints; stacking these
joint-pair descriptors into a vector $\mathbf{g}$, the bank reconstructs it as:
\begin{equation}
\text{Signature Distillation:}\quad\hat{\mathbf{g}} \;=\; \mathbf{W}_m \;\mathrm{softmax}(\mathbf{W}_q\,\mathbf{g}),
\label{eq:prn}
\end{equation}
where $\mathbf{W}_q$ queries the bank and the softmax weight reflects how well each prototype matches $\mathbf{g}$.
Because $\hat{\mathbf{g}}$ is a convex combination of prototypes, action-specific patterns not represented in the bank are discarded; operator-consistent coordination receives high attention weights and is retained.
The distilled $\hat{\mathbf{g}}$ drives the class-specific contrastive loss $\mathcal{L}_{\mathrm{csc}}$ in \secref{sec:architecture} (details in \appref{sec:app-training}).

\subsection{Temporal Aggregation}
\label{sec:temporal}
The aggregation in \equref{eq:spatial} is applied per frame $t$, combining joint features spatially using the trajectory-level adjacency $\bar{\mathbf{A}}^{(h)}_k$; it produces one spatially-enriched output per frame and does not explicitly model how those outputs evolve across frames.
Applying $\mathcal{S}$ to every frame with shared weights yields a per-frame feature tensor $\mathbf{Y} \in \mathbb{R}^{J \times C_{\mathrm{out}} \times T}$, which we then aggregate along the time axis.
A single temporal convolution captures dynamics at one temporal scale, but operator signatures manifest at multiple scales: fine-grained joint dynamics over a few frames as well as slow, trajectory-wide tendencies such as peak limb velocity or the rhythm of torso rotation.
As illustrated in \figref{fig:overview}, we run $R$ temporal convolutions in parallel, each with a distinct dilation rate~\cite{msg3d, chen2021channel}:
\begin{equation}
\text{Multi-scale Temporal Conv:}\quad\mathcal{T}(\mathbf{Y})_j \;=\; \psi\!\left(\operatorname{concat}_{r=1}^{R}\bigl(\mathbf{W}^{\mathrm{tmp}}_r \ast_{d_r} \mathbf{Y}_j\bigr)\right),
\label{eq:temporal}
\end{equation}
where $\mathbf{Y}_j \in \mathbb{R}^{C_{\mathrm{out}} \times T}$ is joint $j$'s time series; $\ast_{d_r}$ is 1-D convolution with dilation $d_r$ (the kernel skips $d_r{-}1$ frames between taps, widening the temporal receptive field without adding parameters); $\operatorname{concat}$ stacks the $R$ branch outputs along the channel axis; and $\psi$ is a learned linear projection.
Setting $d_r{=}1$ on one branch captures short bursts of joint activity; larger $d_r$ on other branches captures slow trends spanning much of the trajectory, all within one layer at the same parameter budget.

\subsection{Architecture and Training}
\label{sec:architecture}
\system stacks spatiotemporal layers, each composing the spatial graph convolution (\secref{sec:spatial}) and the multi-scale temporal convolution (\secref{sec:temporal}) with batch normalization, a residual connection, and dropout.
Early layers operate at full temporal resolution and capture fine-grained per-frame features; two strided intermediate layers progressively widen the temporal receptive field.
A global average pool over the joint and time dimensions yields the trajectory embedding $\mathbf{z}$, which task-specific heads decode into operator attributes.
Architecture and training hyperparameters are in \tabref{tab:hyperparams} (\appref{sec:app-training}).

\shortsectionBf{Training.}
We train a separate \system instance per attribute.
The trajectory embedding $\mathbf{z}$ is decoded by a task-specific head: a softmax classifier for gender and identity, and a linear regressor for age, height, and weight.
For each attribute we minimize a task loss augmented with the class-specific contrastive term on the distilled $\hat{\mathbf{g}}$ from \secref{sec:spatial}~\cite{protogcn}:
\begin{equation}
\text{Training Objective:}\quad\mathcal{L} \;=\; \mathcal{L}_{\mathrm{task}} \;+\; \lambda_{\mathrm{csc}}\, \mathcal{L}_{\mathrm{csc}},
\label{eq:loss}
\end{equation}
where $\mathcal{L}_{\mathrm{task}}$ is cross-entropy with label smoothing for classification (gender, identity) and MSE for regression (age, height, weight).
The contrastive term $\mathcal{L}_{\mathrm{csc}}$ is activated after a warm-up period; all other hyperparameters are listed in \tabref{tab:hyperparams} and detailed in \appref{sec:app-training}.

\section{Experiments}
\label{sec:experiments}

In this section, we describe UNVEIL's evaluation setup (Sec.~\ref{sec:setup}),
present quantitative results across six inference tasks and three retargeting
implementations (Sec.~\ref{sec:results}), report ablations and interpretability analyses that characterize the emergence of operator motion patterns in the retargeted trajectories (Sec.~\ref{sec:analysis} and Sec.~\ref{sec:interpretable_features}), and ask what the leakage means for the operators who provide the data and whether it can be reduced (Sec.~\ref{sec:anon_eval}).

\subsection{Setup}
\label{sec:setup}

\shortsectionBf{BONES-SEED dataset~\cite{bonesseed2025}.}
BONES-SEED is a large-scale motion-capture dataset, central to SONIC's training pipeline~\cite{luo2025sonic}, containing $142{,}220$ G1-retargeted trajectories from $522$ operators across $20$ activity categories (locomotion, dance, sports, everyday activities, etc.). Each \emph{demonstration} is one operator performing one activity, available as both a human motion trajectory and a G1 joint-angle trajectory. Each operator carries a pseudonymous label, which we treat as that operator's identity, and the demographic metadata released with the dataset.\footnote{We make no attempt to link any trajectory, label, or attribute to a real person, in keeping with the dataset's terms of use.} Operators span ages $17$--$71$\,yr, heights $145$--$199$\,cm, weights $38$--$145$\,kg, with a balanced gender split (distributions and G1 joint layout in \appref{app:dataset}). This pairing of retargeted trajectories with operator labels, across many operators and activities, enables us to study whether retargeted humanoid datasets remember their operators.

\shortsectionBf{Two axes of generalization.}
A retargeted dataset presents two distinct kinds of novelty at inference: a known operator captured in a new demonstration, or an operator absent from training entirely. We evaluate both by constructing two train/test splits from the same pool of operators.
\\$~\bullet$~The \emph{unseen-demos-of-seen-operators} protocol holds out a disjoint set of \emph{demonstrations} from operators who also appear in training. Every test operator is known, but each held-out demonstration is unseen, so it isolates generalization across demonstrations: can \system recognize a known operator's signature in a demonstration it was not trained on?
\\$~\bullet$~The \emph{unseen-operators} protocol holds out a disjoint set of \emph{operators}, whose demonstrations never appear in training. Both the operators and their demonstrations are new, so it isolates generalization across the population: do the learned attribute cues transfer to people \system has never encountered?

Re-identification and linkage are defined only under the unseen-demos-of-seen-operators protocol, since matching a query to a known operator requires that operator to be enrolled during training; attribute inference (gender, age, height, weight) is evaluated under both.

\shortsectionBf{Tasks and metrics.}
We evaluate \system on six inference tasks that recover operator attributes from retargeted trajectories. Gender classification reports accuracy. Age, height, and weight are continuous regression tasks evaluated by median absolute error (MedAE). Re-identification classifies a held-out trajectory into one of the operators seen during training with a softmax classifier over the trajectory embedding, reporting Top-1 and Top-5 accuracy. Linkage decides whether two trajectories were produced by the same operator by thresholding their pairwise cosine similarity, reporting accuracy.

\begin{table}[t]
\centering
\small
\caption{\textbf{\system's performance across inference tasks, evaluation
  settings, and retargeting implementations.}
  SOMA is the retargeting pipeline used by BONES-SEED; OmniRetarget and GMR
  are applied to the same human motion data to produce independently
  retargeted G1 trajectories. 
  }
\label{tab:results-main}
\setlength{\tabcolsep}{3.2pt}
\renewcommand{\arraystretch}{1.2}
\definecolor{taskblue}{HTML}{1B3A5C}
\definecolor{settinggreen}{HTML}{1B5C3A}
\resizebox{\textwidth}{!}{%
\begin{tabular}{l l c c c c c c}
\toprule
& \multicolumn{1}{c}{\makecell[l]{\hfill\textcolor{taskblue}{\textbf{Task} $\rightarrow$} \\ \textcolor{settinggreen}{\textbf{Evaluation\ Setting} $\downarrow$}\hfill}}
& \textcolor{taskblue}{\makecell{\textbf{Gender}\\Acc(\%)$\uparrow$}} 
& \textcolor{taskblue}{\makecell{\textbf{Weight}\\MedAE$\downarrow$}} 
& \textcolor{taskblue}{\makecell{\textbf{Height}\\MedAE$\downarrow$}} 
& \textcolor{taskblue}{\makecell{\textbf{Age}\\MedAE$\downarrow$}} 
& \textcolor{taskblue}{\makecell{\textbf{Re-ID}\\Top-1 | Top-5 Acc(\%)$\uparrow$}} 
& \textcolor{taskblue}{\makecell{\textbf{Linkage}\\Acc(\%)$\uparrow$}} \\
\midrule
\multirow{2}{*}{\textbf{SOMA}~\cite{saito2026soma}}
& \textcolor{settinggreen}{Unseen operators}               & 83.4 & 5.3\,kg  & 3.9\,cm  & 2.1\,yr & ---              & ---   \\
& \textcolor{settinggreen}{Unseen demos of seen operators}  & 96.0 & 1.9\,kg  & 1.9\,cm  & 1.6\,yr & 97.2\, | \,98.8  & 92.4  \\
\midrule
\multirow{2}{*}{\textbf{OmniRetarget}~\cite{yang2025omniretarget}}
& \textcolor{settinggreen}{Unseen operators}               & 80.9 & 6.3\,kg  & 5.1\,cm  & 1.8\,yr & ---              & ---   \\
& \textcolor{settinggreen}{Unseen demos of seen operators}  & 94.6 & 4.3\,kg  & 3.2\,cm  & 1.7\,yr & 90.5\, | \,95.6  & 88.7  \\
\midrule
\multirow{2}{*}{\textbf{GMR}~\cite{araujo2025gmr}}
& \textcolor{settinggreen}{Unseen operators}               & 76.1 & 8.4\,kg  & 5.7\,cm  & 2.6\,yr & ---              & ---   \\
& \textcolor{settinggreen}{Unseen demos of seen operators}  & 91.0 & 4.2\,kg  & 4.1\,cm  & 1.9\,yr & 90.8\, | \,97.2  & 90.2  \\
\bottomrule
\end{tabular}%
}
\end{table}

\begin{figure}
    \centering
    \includegraphics[width=\linewidth]{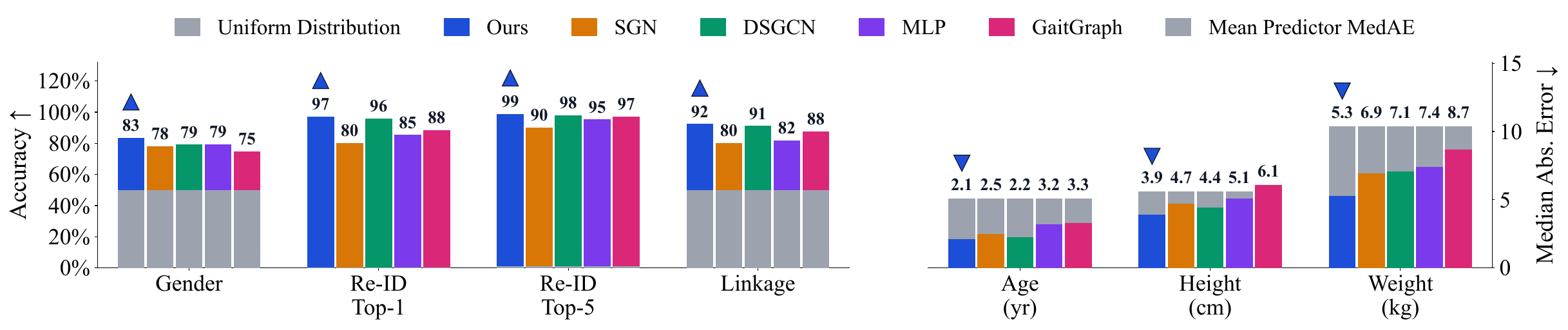}
 \caption{\textbf{\system outperforms four baselines spanning three modeling families}: adapted spatial-graph designs (SGN, DSGCN), a simple joint-feature MLP, and GaitGraph, a skeleton-based gait-recognition model. Left: classification accuracy (gender, re-identification Top-1/Top-5, linkage); right: regression error as median absolute error (MedAE, $\downarrow$) for age, height, and weight. \system consistently leads on every task.}
    \label{fig:improvement-over-baseline}
\end{figure}

\shortsectionBf{Calibrating a first-of-its-kind result.} This work provides the first evidence of operator attributes leaking through retargeted humanoid trajectories collected for robot learning. While no direct baselines exist, we calibrate our results in two ways. First, we report intuitive task-specific chance references: $50\%$ accuracy for gender and linkage, the MedAE of the mean predictor for regression tasks, and $1/N_{\text{operators}}$ for re-identification. %
Second, since no prior method targets operator inference on robot trajectories, we build baselines from three skeleton-based architectures developed for human motion (GaitGraph~\cite{teepe2021gaitgraph} from gait recognition, and SGN~\cite{zhang2020sgn} and DSGCN~\cite{dsgcn} from action recognition), together with a two-layer MLP over motion features as a baseline without skeleton structure.
Each replaces \system's hierarchical spatial convolution and temporal aggregation modules with its own architecture, keeps the task-specific heads (\secref{sec:architecture}), and is trained from scratch on retargeted G1 trajectories under the same splits and protocol. We adapt code from the official releases, with implementation details in \appref{sec:suplementary_results}.

\subsection{Quantitative Results}
\label{sec:results}
\shortsectionBf{Humanoid datasets \textit{do} carry operator attributes~(\tabref{tab:results-main}, \figref{fig:improvement-over-baseline}).}
From humanoid trajectories alone, \system infers gender at $83.4\%$ accuracy on operators never seen during training, $33.4$\,pp above chance.
For continuous attributes under the same unseen-operators protocol, \system attains a median absolute error (MedAE) of $2.1$\,yr for age, $3.9$\,cm for height, and $5.3$\,kg for weight; that is, for at least half of these previously unseen operators, \system predicts age, height, and weight to within roughly two years, four centimeters, and five kilograms, respectively.
On seen operators with held-out demonstrations, gender accuracy rises to $96.0\%$ and the regression errors decrease further.

\shortsectionBf{Retargeted trajectories function as soft biometrics for operator identity (\tabref{tab:results-main}).}
\system re-identifies the operator behind a retargeted G1 trajectory with $97.2\%$ Top-1 accuracy, roughly $400\times$ the $1/N_{\text{operators}}$ chance baseline of $0.2\%$.
The same embedding supports operator linkage, deciding whether two trajectories belong to the same operator, at $92.4\%$ accuracy against a $50\%$ chance baseline.
This near-saturated performance indicates that retargeted humanoid trajectories carry operator signatures strong enough to serve as soft biometrics.

\shortsectionBf{Leakage persists across retargeting implementations (\tabref{tab:results-main}).}
\tabref{tab:results-main} reports results for three retargeting pipelines applied to the same human motion data: SOMA (the frame-by-frame IK shipped with BONES-SEED), OmniRetarget~\cite{yang2025omniretarget} (which enforces interaction and contact constraints), and GMR~\cite{araujo2025gmr} (which uses two-stage inverse kinematics at each frame). Despite these different retargeting formulations, operator attributes remain recoverable: unseen-operator gender prediction stays at $80.9\%$ and $76.1\%$, and Top-1 re-identification at $90.5\%$ and $90.8\%$ for OmniRetarget and GMR, respectively. This shows that the leakage is a structural property of the retargeting transform, not an artifact of any single implementation.

\begin{table}[t]
\centering
\caption{\textbf{Ablation study of \system.} Each row removes one component (marked~\xmark) while keeping the other two (marked~\cmark). $\downarrow$ indicates the change from the full model. The first row is our full model.}
\label{tab:ablation}
\vspace{4pt}
\small
\definecolor{tickgreen}{RGB}{223,240,216}  %
\definecolor{crossred}{RGB}{248,215,218}   %
\newcommand{\cmarkcell}{\cellcolor{tickgreen}\textcolor{green!55!black}{\ding{51}}}
\newcommand{\xmarkcell}{\cellcolor{crossred}\textcolor{red!70!black}{\ding{55}}}
\begin{tabular}{@{}ccc|cc|cc@{}}
\toprule
\multicolumn{3}{c|}{\textbf{UNVEIL Components}} &
\multicolumn{2}{c|}{\textbf{Gender Accuracy(\%)}} &
\multicolumn{2}{c}{\textbf{Re-ID Accuracy(\%)}} \\
\cmidrule(r){1-3} \cmidrule(lr){4-5} \cmidrule(l){6-7}
\begin{tabular}[c]{@{}c@{}}Kinematic\\Encoding\end{tabular} &
\begin{tabular}[c]{@{}c@{}}Hierarchical\\Spatial Graph\end{tabular} &
\begin{tabular}[c]{@{}c@{}}Temporal\\Aggregation\end{tabular} &
\begin{tabular}[c]{@{}c@{}}Seen Operator\\Unseen Demo\end{tabular} &
\begin{tabular}[c]{@{}c@{}}Unseen\\Operator\end{tabular} &
Top-1 & Top-5 \\
\midrule
\cmarkcell & \cmarkcell & \cmarkcell &
\textbf{96.0} & \textbf{83.4} &
\textbf{97.2} & \textbf{98.8} \\
\xmarkcell & \cmarkcell & \cmarkcell &
94.1\,{\scriptsize($\downarrow$1.9)} &
81.2\,{\scriptsize($\downarrow$2.2)} &
93.0\,{\scriptsize($\downarrow$4.2)} &
98.1\,{\scriptsize($\downarrow$0.7)} \\
\cmarkcell & \xmarkcell & \cmarkcell &
93.9\,{\scriptsize($\downarrow$2.1)} &
81.3\,{\scriptsize($\downarrow$2.1)} &
94.7\,{\scriptsize($\downarrow$2.5)} &
98.0\,{\scriptsize($\downarrow$0.8)} \\
\cmarkcell & \cmarkcell & \xmarkcell &
87.7\,{\scriptsize($\downarrow$8.3)} &
76.9\,{\scriptsize($\downarrow$6.5)} &
86.7\,{\scriptsize($\downarrow$10.5)} &
94.7\,{\scriptsize($\downarrow$4.1)} \\
\bottomrule
\end{tabular}
\end{table}

\shortsectionBf{Findings generalize across modeling choices (\figref{fig:improvement-over-baseline}, \appref{sec:suplementary_results}).}
To verify that the leakage is intrinsic to the retargeted trajectories rather than dependent on \system's architecture, we evaluate four baselines with different architectures (\secref{sec:setup}). A two-layer MLP over hand-crafted motion features, with no graph structure or temporal modeling, already recovers $85.3\%$ Top-1 re-identification and $79.4\%$ unseen-operator gender. GaitGraph~\cite{teepe2021gaitgraph}, transferred from a different domain, reaches $88.4\%$ Top-1 re-identification. SGN~\cite{zhang2020sgn} and DSGCN~\cite{dsgcn} perform comparably. All four recover operator attributes above chance across every task (\figref{fig:improvement-over-baseline}), showing that the operator movement dynamics can be recovered independently of the model.
\system's margin comes from jointly modeling spatial joint dependencies and temporal dynamics, which matters most in the harder unseen-operator setting ($83.4\%$ vs.\ $74.8\%$ gender for GaitGraph).

\subsection{Ablations}
\label{sec:analysis}
We ablate each of \system's three components by removing it while keeping the other two, retraining from scratch on the same splits (\tabref{tab:ablation}).
\\~~$\bullet$~~\textit{Motion-derivative features outperform raw joint angles.} Bypassing the kinematic encoder and feeding raw joint angles instead of the encoded velocity and acceleration features costs ${\sim}2$\,pp gender and $4$\,pp Top-1 re-identification, locating operator signal in per-joint motion derivatives rather than static configuration.
\\~~$\bullet$~~\textit{Anatomical subgraphs outperform a single adjacency.} Replacing the intra-limb and limb-torso subgraphs with one fully connected graph over all joints drops gender accuracy by ${\sim}2$\,pp and Top-1 re-identification by $2.5$\,pp, showing separate per-subgraph weights resolve coordination a shared adjacency cannot.
\\~~$\bullet$~~\textit{Temporal aggregation is the most critical component.} Collapsing each demonstration to its mean frame yields the largest drops, gender by $8.3$\,pp and Top-1 re-identification by $10.5$\,pp, confirming \system's premise that operator signatures reside in temporal dynamics rather than any single frame.

\subsection{What Survives Retargeting}
\label{sec:interpretable_features}

\begin{table}[t]
    \small
    \centering
    \caption{\textbf{Operator attributes leave distinct traces in robot motion.} For each attribute, the three motion features with the strongest correlation, averaged over activities. $r$ is the Pearson correlation between the feature and the attribute across operators performing the same activity; $r_{\mathrm{partial}}$ controls for the other three attributes.}
    \label{tab:partial-vs-raw}
    \begin{tabular}{llcc}
        \toprule
        Attribute & Feature & $r$ & $r_{\mathrm{partial}}$ \\
        \midrule
        \multirow{3}{*}{Age}
            & \texttt{waist\_rom}                 & $-0.30$ & $-0.25$ \\
            & \texttt{hip\_peak\_vel}             & $-0.29$ & $-0.28$ \\
            & \texttt{waist\_mean\_vel}           & $-0.27$ & $-0.23$ \\
        \midrule
        \multirow{3}{*}{Height}
            & \texttt{root\_translate\_rom}       & $-0.25$ & $-0.25$ \\
            & \texttt{root\_translate\_peak\_vel} & $-0.19$ & $-0.18$ \\
            & \texttt{ankle\_peak\_vel}           & $-0.16$ & $-0.14$ \\
        \midrule
        \multirow{3}{*}{Weight}
            & \texttt{root\_translate\_peak\_vel} & $-0.25$ & $-0.20$ \\
            & \texttt{waist\_rom}                 & $-0.20$ & $-0.14$ \\
            & \texttt{wrist\_mean\_vel}           & $-0.15$ & $-0.08$ \\
        \midrule
        \multirow{3}{*}{Gender}
            & \texttt{ankle\_rom}                 & $-0.31$ & $-0.18$ \\
            & \texttt{wrist\_rom}                 & $-0.14$ & $-0.13$ \\
            & \texttt{shoulder\_rom}              & $-0.11$ & $-0.10$ \\
        \bottomrule
    \end{tabular}
\end{table}

\begin{figure}[t]
\centering
\includegraphics[width=\textwidth]{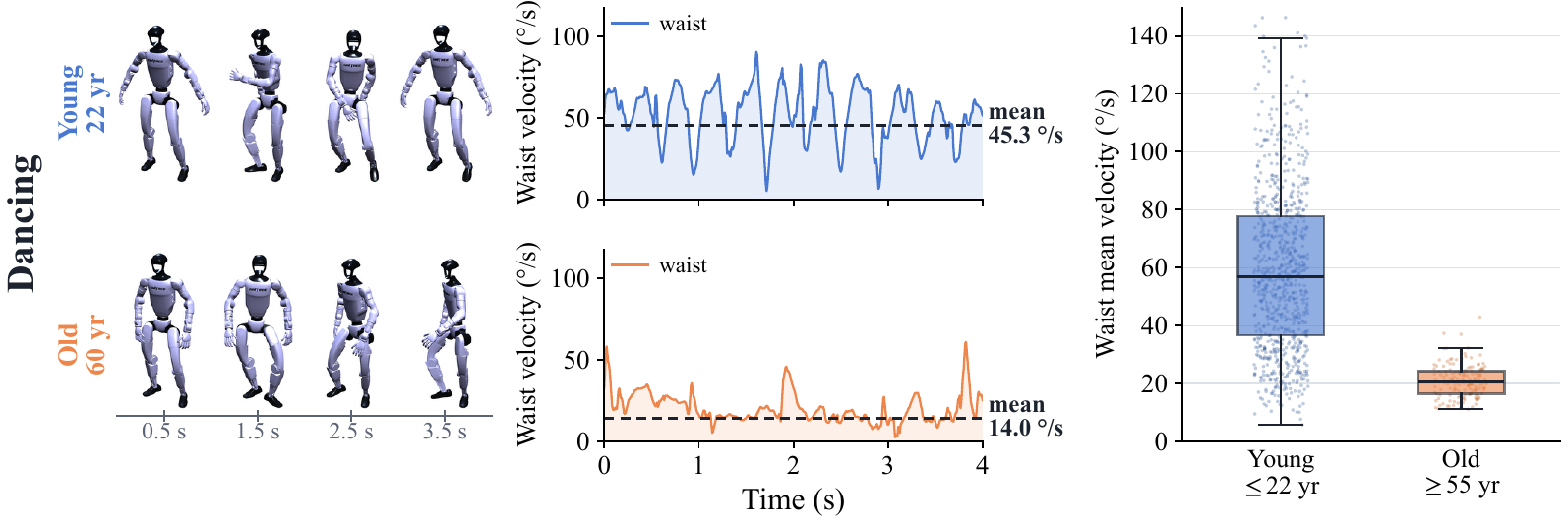}
\caption{\textbf{Operator age survives retargeting.} \textit{Left and center:} operators aged 22 and 60\,yr both perform dancing; the robot operated by the older operator rotates its waist more slowly. \textit{Right:} waist mean velocity over all dancing demonstrations for young (${\leq}22$\,yr) and old (${\geq}55$\,yr) operators; each dot is one demonstration.}
\label{fig:age-pairs}
\end{figure}

Retargeting discards body shape but not the temporal profile of motion. It solves for joint configurations that reproduce the operator's pose frame by frame and places no constraint on how those configurations evolve over time, so velocity profiles, ranges of motion, and coordination timing, which depend on the operator's physiology, pass into the robot trajectory.
To examine what this preserves, we extract $27$ interpretable features per demonstration: the mean velocity, peak velocity, and range of motion of nine body regions (details in \appref{app:correlation-analysis}).

\shortsectionBf{Operator attributes correlate with interpretable motion features (\tabref{tab:partial-vs-raw}).}
We compute the Pearson correlation $r$ between each feature and each attribute across operators performing the same activity. \tabref{tab:partial-vs-raw} lists the three most strongly correlated features per attribute. A negative correlation means that the feature decreases as the attribute increases. For gender, which we code as $0$ for female and $1$ for male, a negative value means that the feature is larger for female operators.
Since the four attributes are mutually correlated in the population (e.g., weight may correlate with height), we also report the partial correlation $r_{\mathrm{partial}}$, which measures how strongly a feature relates to one attribute after accounting for the other three. If $r_{\mathrm{partial}}$ stays close to $r$, the feature tracks that attribute itself. If it shrinks toward zero, the raw correlation was mostly inherited from the other attributes.
Several correlations persist:
\\~~$\bullet$~~\textit{Older operators move their torso less.} Waist range of motion remains correlated with age ($r_{\mathrm{partial}}{=}{-}0.25$), consistent with reduced spinal mobility.
\\~~$\bullet$~~\textit{Taller operators cover less root distance.} Root translation range remains correlated with height ($-0.25$, equal to its raw value).
\\~~$\bullet$~~\textit{Heavier operators produce slower root motion.} Root peak velocity remains correlated with weight but weakens from $-0.25$ to $-0.20$.

\shortsectionBf{Feature correlation generalizes across the population (\figref{fig:age-pairs}).}
\figref{fig:age-pairs} (left and center) compares two operators of different ages performing the same activity.
While dancing, the robot operated by the older operator rotates its waist more slowly (mean $14.0$ vs.\ $45.3\,^{\circ}$/s).
The box plots (\figref{fig:age-pairs}, right) show that across all demonstrations of the same activity, operators aged 55 and older have consistently lower waist mean velocity than operators aged 22 and younger.
The age signature is therefore a property of the retargeted data at the population level.
Our~\href{https://unveil-humanoid-operators.github.io/#interpretable}{project website} visualizes these features on individual demonstrations and for other attributes.

\providecommand{\hd}[1]{\begin{tabular}[b]{@{}c@{}}#1\end{tabular}}

\begin{table}[t]
\centering
\small
\caption{\textbf{Anonymization reduces leakage at a utility cost.} Attributes are inferred by \system; tracking uses a frozen SONIC policy~\cite{luo2025sonic}; mean angular acceleration and jerk measure kinematic smoothness.
}
\label{tab:anon-combined}
\setlength{\tabcolsep}{0pt}
\renewcommand{\arraystretch}{1.1}
\begin{tabular*}{\linewidth}{@{\extracolsep{\fill}}l cccccc cccc}
\toprule
 & \multicolumn{6}{c}{\textbf{Operator Attributes}}
 & \multicolumn{4}{c}{\textbf{Utility}} \\
\cmidrule(l{4pt}r{4pt}){2-7} \cmidrule(l{4pt}){8-11}
 & \hd{Re-ID\\Top-1$\downarrow$}
 & \hd{Linkage\\Acc$\downarrow$}
 & \hd{Gender\\Acc$\downarrow$}
 & \hd{Age\\MedAE$\uparrow$}
 & \hd{Height\\MedAE$\uparrow$}
 & \hd{Weight\\MedAE$\uparrow$}
 & \hd{Action\\Top-1$\uparrow$}
 & \hd{Tracking\\Success$\uparrow$}
 & \hd{Ang.\ Accel.\\(rad/s$^2$)}
 & \hd{Ang.\ Jerk\\(rad/s$^3$)} \\
\midrule
Original & 97.2\% & 92.4\% & 83.4\% & 2.1\,yr & 3.9\,cm & 5.3\,kg & 88.7\% & 91.8\% & 10.4 & 836 \\
Anonymized & 16.8\% & 53.1\% & 51.8\% & 5.4\,yr & 7.7\,cm & 8.5\,kg & 80.0\% & 72.3\% & 5.2 & 278 \\
\bottomrule
\end{tabular*}
\end{table}

\subsection{Implications for Humanoid Learning}
\label{sec:anon_eval}
\label{sec:user_study}

\shortsectionBf{Prospective operators care about the leakage.}
We conducted a $100$-participant survey on Prolific~\cite{prolific} to measure whether the leakage changes prospective operators' willingness to contribute teleoperation data.\footnote{The study was reviewed by our IRB and determined to be exempt.}
Each participant was asked to imagine joining a crowdsourced robot learning program in which their retargeted robot trajectories are shared publicly, and to report their willingness to contribute before and after a disclosure that such trajectories can reveal operator attributes.
Before the disclosure, $73\%$ believed that retargeting conceals the operator. After it, $63\%$ of initially willing participants withdrew.
Among participants unwilling after the disclosure, a technical guarantee that operator attributes cannot be recovered from the released trajectories was the most preferred mitigation ($75\%$).

\shortsectionBf{Anonymization reduces attribute leakage at a utility cost (\tabref{tab:anon-combined}).}
As an initial step toward mitigating this leakage, we disentangle each trajectory into motion and operator factors using two encoders and a shared decoder, trained adversarially against \system.
We then anonymize a trajectory by reconstructing its motion factor with the operator factor of a demographically distant operator (details in \appref{app:utility_app}).
Anonymization reduces UNVEIL's Re-ID Top-1 accuracy from $97.2\%$ to $16.8\%$, brings linkage and gender accuracy near their $50\%$ chance levels, and raises MedAE to $5.4$ yr, $7.7$ cm, and $8.5$ kg for age, height, and weight.
These privacy gains, however, come at a utility cost.
Action recognition Top-1 accuracy drops by $8.7$ pp, and the fraction of clips that a frozen SONIC policy~\cite{luo2025sonic} tracks to completion in simulation falls from $91.8\%$ to $72.3\%$.

Because operator signatures are carried by velocity and acceleration profiles, anonymization suppresses them largely by smoothing motion, halving mean angular acceleration and reducing mean angular jerk to one-third.
With less operator-specific variation, behavioral cloning policies~\cite{robomimic2021} trained on smoothed trajectories perform more evenly across operators, narrowing the success gap between operators at the extremes of each attribute and the rest (\appref{app:utility_app}).
The same smoothing, however, removes the fast, precise motion that complex tasks depend on, so tracking success drops most for contact-rich motions such as object manipulation ($96.4\%$ to $55.4\%$).

\section{Conclusion}

We have taken a first step toward characterizing operator privacy in retargeted humanoid datasets, and provide the structure necessary for advancing future work along several axes.
Our current analysis focuses on a single robot morphology, so extending it to platforms with different joint layouts is the natural next step, as is asking whether operator signatures propagate into the policies trained on retargeted data.
Where they do, the answer is not always to remove them. In personalization and natural human-robot interaction, operator style is the object of study, and consent and access control are the instruments for protecting the operators who provide it. Where data is released publicly, anonymization becomes necessary, and our baseline, trained without a physics objective, leaves room for generative alternatives~\cite{petrovich2021actor,tevet2023mdm} that preserve motion fidelity better.
Studying how working operators and data collectors actually handle operator privacy is needed to turn our findings into practice. We have released our source code and study protocols to support these directions.

\section*{Acknowledgments}
We thank the NeurIPS reviewers and AC for their valuable feedback. This work uses Motion Data by Bones Studio (\url{https://bones.studio/}). We thank Bones Studio for creating and releasing the BONES-SEED dataset~\cite{bonesseed2025}, whose scale and per-operator metadata made this study possible. This work was partially supported by the National Science Foundation (NSF) under grant CNS-2544561 and by the Department of Computer Science in the Donald Bren School of Information and Computer Sciences at the University of California, Irvine. The findings and conclusions presented in this paper are solely those of the authors and do not necessarily represent the views of the NSF.

\clearpage
\appendix
\renewcommand{\thetable}{\thesection.\arabic{table}}
\renewcommand{\thefigure}{\thesection.\arabic{figure}}
\renewcommand{\theequation}{\thesection.\arabic{equation}}
\setcounter{table}{0}
\setcounter{figure}{0}
\setcounter{equation}{0}

\section{Appendix}              %
\label{app:root}

\addcontentsline{toc}{section}{Appendix}
\begin{itemize}[leftmargin=1.5em, label={}, itemsep=2pt]
    \item \textbf{\ref{app:dataset}}: Dataset details including BONES-SEED attribute distributions and the Unitree G1 joint layout.
    \item \textbf{\ref{sec:app-training}}: Training details including hyperparameters, architecture specifics, and compute requirements.
    \item \textbf{\ref{sec:suplementary_results}}: Additional baselines and architecture comparisons. We adapt four architectures (MLP, GaitGraph~\cite{teepe2021gaitgraph}, SGN~\cite{zhang2020sgn}, and DSGCN~\cite{dsgcn}) to our pipeline under the same evaluation protocol as \tabref{tab:results-main}, showing that the leakage is intrinsic to the data rather than dependent on UNVEIL's design.
    \item \textbf{\ref{app:correlation-analysis}}: Correlation analysis details covering feature extraction, aggregation, and the raw and partial correlation analysis.
    \item \textbf{\ref{app:utility_app}}: Anonymization method and objective, SONIC tracking and motion quality, and behavioral cloning equity.
    \item \textbf{\ref{app:survey}}: User study protocol and the survey questions shown to participants.
\end{itemize}

\subsection{Dataset Details}
\label{app:dataset}

\begin{figure}[ht]
    \centering
    \begin{minipage}{0.24\linewidth}
        \centering
        \includegraphics[width=\linewidth]{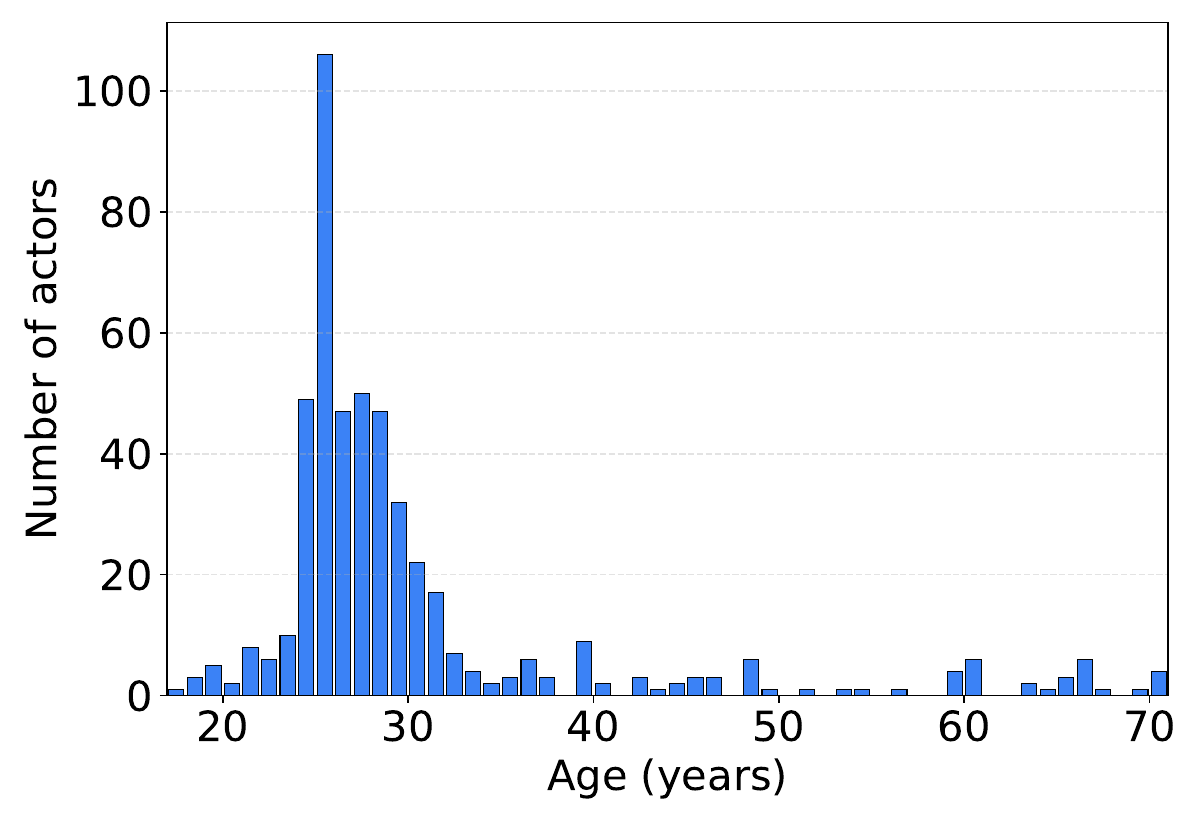}
        \vspace{-2mm}
    \end{minipage}
    \hfill
    \begin{minipage}{0.24\linewidth}
        \centering
        \includegraphics[width=\linewidth]{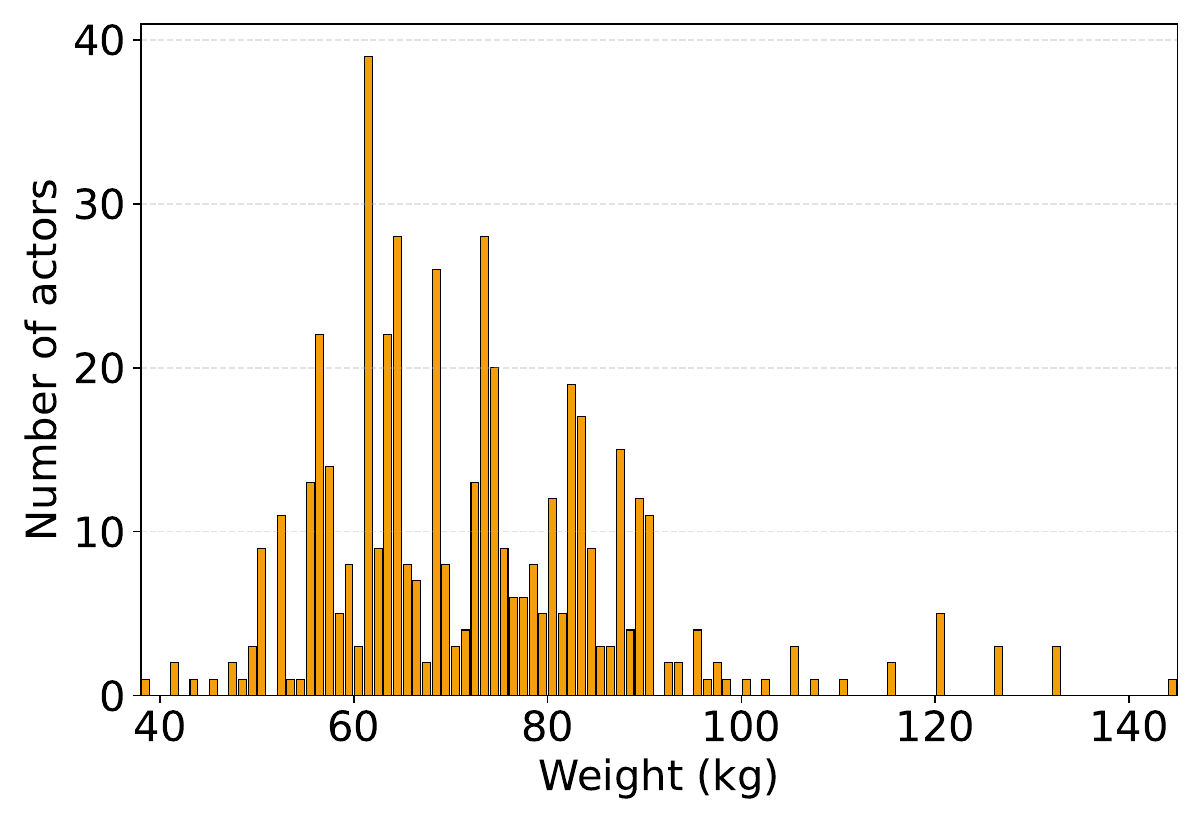}
        \vspace{-2mm}
    \end{minipage}
    \hfill
    \begin{minipage}{0.24\linewidth}
        \centering
        \includegraphics[width=\linewidth]{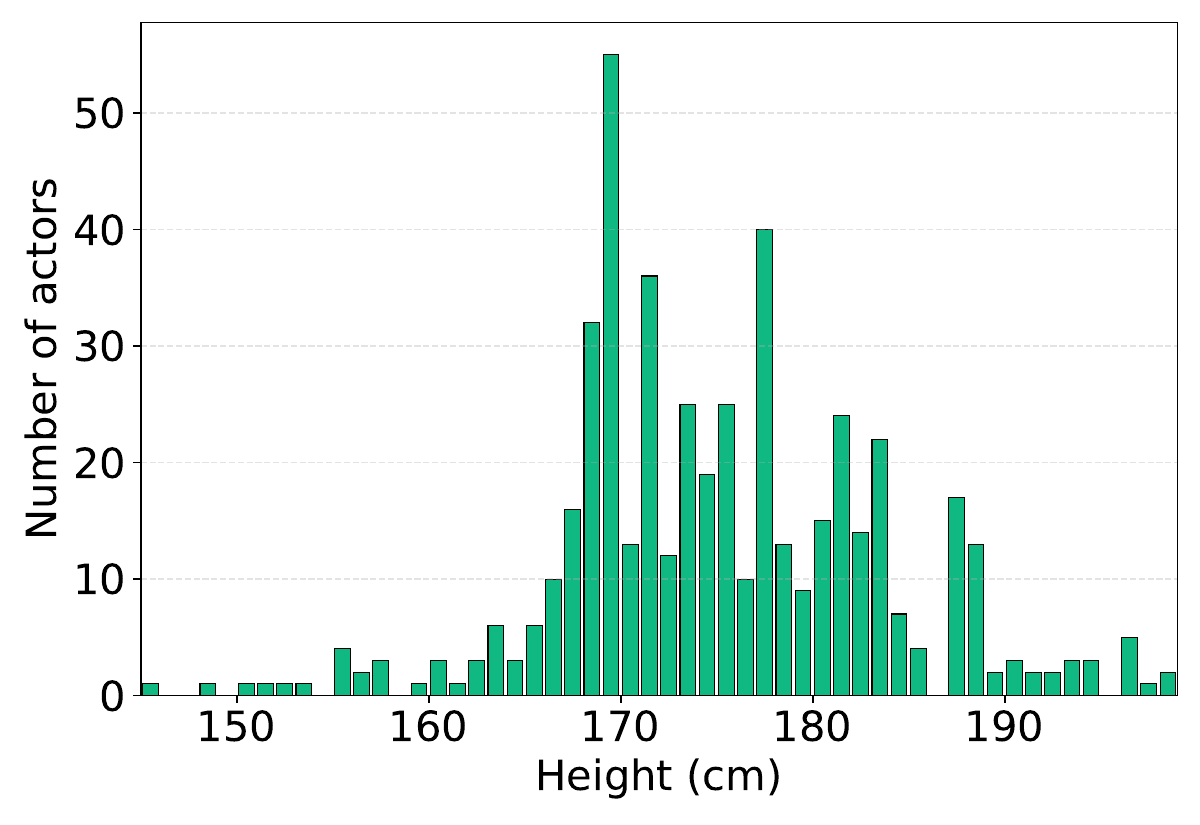}
        \vspace{-2mm}
    \end{minipage}
    \hfill
    \begin{minipage}{0.24\linewidth}
        \centering
        \includegraphics[width=\linewidth]{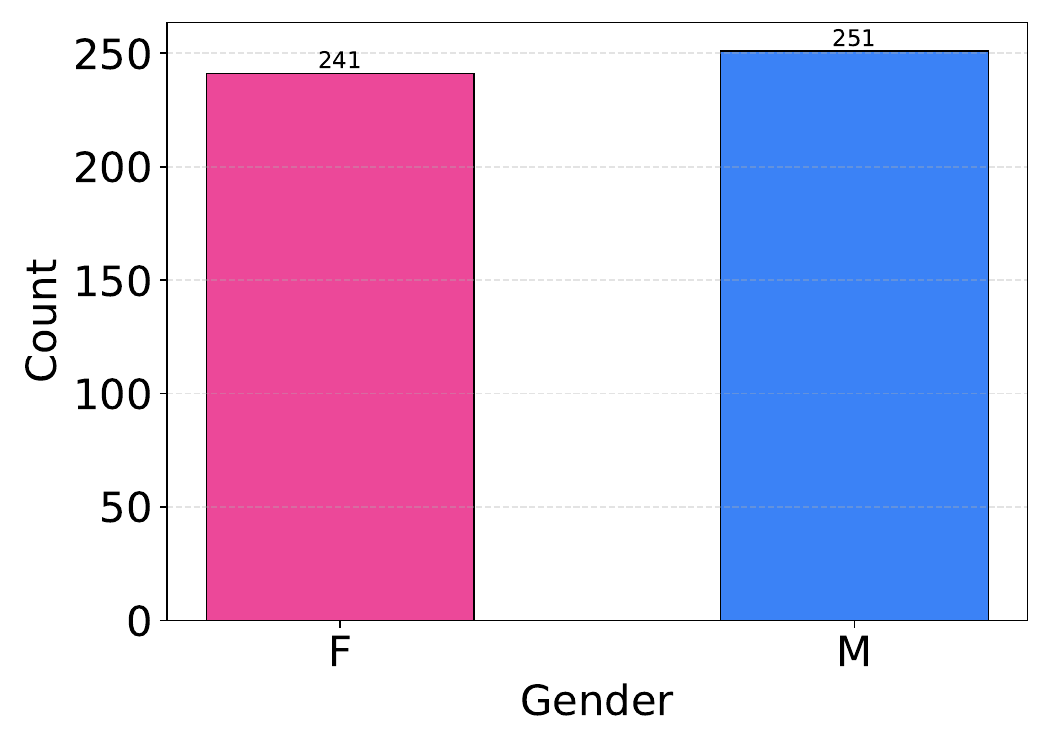}
        \vspace{-2mm}
    \end{minipage}

    \caption{Distribution of operator attributes in the dataset, including age, height, weight, and gender.}
    \label{fig:attribute-distributions}
\end{figure}

\shortsectionBf{Attribute distributions.}
We report the distribution of the four operator attributes in \figref{fig:attribute-distributions}. The dataset spans ages 17--71\,yr, heights 145--199\,cm, and weights 38--145\,kg, and has an approximately balanced gender split (241\,F, 251\,M).

\shortsectionBf{G1 retargeted trajectory format.}
Each retargeted trajectory is a sequence of frames, each with $J{=}15$ joint configurations and $35$ total channels, sampled at 120\,Hz. \tabref{tab:g1-joints} details the kinematic layout. The root provides 6 degrees of freedom (3 translational, 3 rotational); the remaining 29 channels are joint angles distributed across 13 actuated joints grouped into five kinematic chains: left leg (hip, knee, ankle), right leg (hip, knee, ankle), torso (waist, root), left arm (shoulder, elbow, wrist), and right arm (shoulder, elbow, wrist). 

\begin{table}[h]
\centering
\caption{Unitree G1 retargeted joint layout. Each row specifies a joint, its degrees of freedom, and the kinematic group it belongs to for \system's graph construction.}
\label{tab:g1-joints}
\setlength{\tabcolsep}{6pt}
\renewcommand{\arraystretch}{1.1}
\begin{tabular}{l c l l}
\toprule
\textbf{Joint} & \textbf{Channels} & \textbf{DoF} & \textbf{Kinematic Group} \\
\midrule
Root translation & 3 & translateX/Y/Z & Torso \\
Root rotation    & 3 & rotateX/Y/Z    & Torso \\
\midrule
Left hip      & 3 & pitch, roll, yaw & Left leg \\
Left knee     & 1 & pitch            & Left leg \\
Left ankle    & 2 & pitch, roll      & Left leg \\
Right hip     & 3 & pitch, roll, yaw & Right leg \\
Right knee    & 1 & pitch            & Right leg \\
Right ankle   & 2 & pitch, roll      & Right leg \\
\midrule
Waist         & 3 & pitch, roll, yaw & Torso \\
\midrule
Left shoulder  & 3 & pitch, roll, yaw & Left arm \\
Left elbow     & 1 & pitch            & Left arm \\
Left wrist     & 3 & pitch, roll, yaw & Left arm \\
Right shoulder & 3 & pitch, roll, yaw & Right arm \\
Right elbow    & 1 & pitch            & Right arm \\
Right wrist    & 3 & pitch, roll, yaw & Right arm \\
\midrule
\textbf{Total} & \textbf{35} & & \\
\bottomrule
\end{tabular}
\end{table}

\subsection{Training Details}
\label{sec:app-training}

We construct the static adjacency from the Unitree G1 kinematic tree and group its 35 control DoFs into $J{=}15$ joints; joints with fewer than three rotational DoFs are zero-padded so that every joint carries $3$ input features.
The trajectory embedding $\mathbf{z}$ is decoded by a softmax classifier over the $393$ training operators for re-identification, a two-way softmax for gender, and a linear regressor for age, height, and weight.
All experiments run on a single NVIDIA RTX 4090 GPU (24\,GB), and one epoch over the training split takes about 2000 seconds.

\shortsectionBf{Kinematic subgraph structure.}
The intra-limb hierarchy ($h{=}1$) contains one subgraph $\mathcal{G}^{(1)}_k = (\mathcal{V}_k, \mathcal{E}_k)$ for each body group $k \in \{\mathrm{T}, \mathrm{LA}, \mathrm{RA}, \mathrm{LL}, \mathrm{RL}\}$, restricted to the joints and edges within that group.
The limb-torso hierarchy ($h{=}2$) contains one subgraph $\mathcal{G}^{(2)}_k = (\mathcal{V}_k \cup \mathcal{V}_{\mathrm{T}},\; \mathcal{E}_k \cup \mathcal{E}_{\mathrm{T}} \cup \{e_k\})$ for each limb $k \in \{\mathrm{LA}, \mathrm{RA}, \mathrm{LL}, \mathrm{RL}\}$, where $e_k \in \mathcal{E}$ is the edge connecting the limb's proximal joint to the torso.
Each binary adjacency $\mathbf{A}^{(h)}_k$ is defined over all $J$ joints, with entries $1$ for connected pairs and self-loops within the subgraph and $0$ elsewhere, so joints outside the subgraph are not updated by it.

\shortsectionBf{Adaptive adjacency and signature bank.}
Within each subgraph, two learned projections map the per-frame features to query and key streams, which are averaged over time to give one embedding per joint, $\mathbf{Q}$ and $\mathbf{K}$.
Dropping the subgraph indices, the correlation and contrast adjacencies of \equref{eq:mte} are
\begin{equation}
\mathbf{A}^{\mathrm{cor}} = \mathrm{softmax}\!\left(\mathbf{Q}\mathbf{K}^{\top}\right), \qquad
\mathbf{A}^{\mathrm{con}} = \tanh\!\left(\mathbf{Q}\,\boxminus\,\mathbf{K}\right).
\label{eq:app-cor}
\end{equation}
Here, $\boxminus$ computes the difference between every query–key pair separately for each feature channel, producing one contrast adjacency matrix per channel.
The scales $\alpha^{(h)}_k$ and $\beta^{(h)}_k$ are initialized to zero, so training starts from the static adjacency $\tilde{\mathbf{A}}^{(h)}_k$.
The signature bank of \equref{eq:prn} holds $n_p{=}100$ learned prototypes, stored as the columns of $\mathbf{W}_m$.
We flatten the final layer’s composite adjacency into $\mathbf{g}$. The signature bank reconstructs $\mathbf{g}$ as a weighted average of its 100 prototypes, using the softmax weights in \equref{eq:prn}.

\shortsectionBf{Class-specific contrastive loss.}
The class-specific contrastive loss $\mathcal{L}_{\mathrm{csc}}$ of
\equref{eq:loss} follows the prototype learning network~\citep{protogcn}: instead of contrasting samples against one another,
it contrasts each sample against a bank of momentum-updated \emph{class
prototypes}, tightening the distilled signature $\hat{\mathbf{g}}$ around its class
and pushing classes apart.
We collapse $\hat{\mathbf{g}}$ to a contrastive feature $\mathbf{f}\in\mathbb{R}^{H}$
($H{=}256$) by channel-wise average pooling followed by a learnable linear map,
and $\ell_2$-normalize it.
The bank $\{\mathbf{m}_k\}_{k=1}^{K}$ stores one prototype per class; each is a
momentum estimate of its class centroid, updated every step from the batch mean
$\bar{\mathbf{f}}_k$ of the class-$k$ features,
\begin{equation}
  \mathbf{m}_k \;\leftarrow\;
  \mu\,\mathbf{m}_k + (1-\mu)\,\bar{\mathbf{f}}_k,
  \qquad \mu = 0.9 .
\end{equation}
$\mathcal{L}_{\mathrm{csc}}$ is the resulting prototypical InfoNCE, treating the
sample's own prototype $\mathbf{m}_k$ as the sole positive and the remaining
$\mathbf{m}_{l\neq k}$ as negatives,
\begin{equation}
  \mathcal{L}_{\mathrm{csc}}
  = -\,\log
  \frac{\exp\!\big(\mathbf{f}^{\top}\mathbf{m}_k / \tau_{\mathrm{csc}}\big)}
       {\sum_{l=1}^{K}\exp\!\big(\mathbf{f}^{\top}\mathbf{m}_l / \tau_{\mathrm{csc}}\big)},
\end{equation}
whose numerator enforces compactness toward the true centroid and whose
denominator disperses the centroids, with $\tau_{\mathrm{csc}}$ the temperature.

\shortsectionBf{Training schedule.}
  We optimize with AdamW at learning rate $10^{-3}$ and weight decay $10^{-4}$,
  with a batch size of $32$ and gradient clipping at norm $5.0$.
  The contrastive term $\mathcal{L}_{\mathrm{csc}}$ is disabled for the first $8$ epochs (warm-up), so the
  network first learns a useful feature space under the primary task loss before
  $\mathcal{L}_{\mathrm{csc}}$ starts shaping it.
  Training runs for up to $400$ epochs with early stopping after $40$ evaluation
  cycles without improvement on the held-out split.
  Per-frame inputs are globally normalized to zero mean and unit variance using
  statistics from the training split, with light additive Gaussian augmentation
  ($\sigma{=}0.01$) and temporal masking (set a random $5\%$ of frames per clip
  to zero) during training only.
\tabref{tab:hyperparams} lists the main hyperparameters.

\begin{table}[h]
  \centering
  \small
  \caption{Main hyperparameters of UNVEIL.}
  \label{tab:hyperparams}
  \begin{tabular*}{0.7\linewidth}{@{\extracolsep{\fill}}lc@{}}
  \toprule
  \textbf{Hyperparameter} & \textbf{Value} \\
  \midrule
  \multicolumn{2}{@{}l}{\textit{Input}} \\
  \quad Joints ($J$)                                  & 15 \\
  \quad Sequence length ($T$)                       & 256 \\
  \quad Frame rate                                   & 30\,fps \\
  \midrule
  \multicolumn{2}{@{}l}{\textit{Architecture}} \\
  \quad ST layers ($N$)                                & 10 \\
  \quad Base channels                                  & 96 \\
  \quad Signature-bank prototypes ($n_p$)              & 100 \\
  \quad Trajectory embedding dim                       & 256 \\
  \midrule
  \multicolumn{2}{@{}l}{\textit{Loss}} \\
  \quad $\mathcal{L}_{\mathrm{csc}}$ weight ($\lambda_{\mathrm{csc}}$)      & 0.1 \\
  \quad $\mathcal{L}_{\mathrm{csc}}$ temperature ($\tau_{\mathrm{csc}}$)    & 0.125 \\
  \quad Contrastive warm-up epochs                     & 8 \\
  \midrule
  \multicolumn{2}{@{}l}{\textit{Optimization}} \\
  \quad Optimizer                                      & AdamW \\
  \quad Learning rate                                & $10^{-3}$ \\
  \quad Weight decay                                 & $10^{-4}$ \\
  \quad Batch size                                     & 32 \\
  \quad Max epochs                                   & 400 \\
  \bottomrule
  \end{tabular*}
\end{table}

\subsection{Additional Baseline Results}
\label{sec:suplementary_results}

We evaluate four baselines under the same splits and protocol as \tabref{tab:results-main}; results are in \tabref{tab:appendix-results-other-techniques}.

\shortsectionBf{MLP.}
A two-layer MLP (256 and 128 units, ReLU, dropout $0.3$) takes the 27 interpretable features of \appref{app:feat-extraction} as input.
It has no access to joint connectivity or frame-level temporal information.

\shortsectionBf{GaitGraph~\cite{teepe2021gaitgraph}.}
GaitGraph is a ResGCN-based network for skeleton-based gait recognition, which we adapt by building its adjacency from the G1 kinematic tree and feeding it the same input as \system.
It tests whether an architecture designed for human gait recognition picks up operator signatures from retargeted trajectories.

\shortsectionBf{SGN~\cite{zhang2020sgn}.}
Following Zhang et al.~\cite{zhang2020sgn}, we concatenate each joint's dynamics feature with a learned joint-type embedding.
A content-adaptive adjacency, computed per frame by non-local attention over joints, drives three residual GCN layers (128, 256, and 256 channels).
Joints are then max-pooled into a frame-level vector with an added frame-index embedding, and two temporal convolutions (256 and 512 channels) produce the sequence representation.

\shortsectionBf{DSGCN~\cite{dsgcn}.}
Following Xie et al.~\cite{dsgcn}, we split each spatial graph convolution into three parallel branches over five body parts (two arms, two legs, and the trunk): a node type-aware branch with part-specific projections, an edge type-aware branch with a separate transformation for each of the 15 body-part-pair edge types, and a general adaptive-graph branch.
The branch outputs are concatenated and fused by a $1{\times}1$ convolution in each of the ten layers (64 base channels, doubled at the 5th and 8th layers).
DSGCN is trained with SGD with momentum $0.9$ and weight decay $5{\times}10^{-4}$, starting from a learning rate of $0.1$ that decays by cosine annealing over 100 epochs.

\begin{table}[t]
\centering
\caption{Operator attribute inference using four baseline architectures adapted to our pipeline. Full protocol matches \tabref{tab:results-main}. MLP and GaitGraph use no spatiotemporal graph convolution specific to our design; SGN and DSGCN replace \system's spatial graph with well-tested alternatives.}
\label{tab:appendix-results-other-techniques}
\setlength{\tabcolsep}{3.2pt}
\renewcommand{\arraystretch}{1.2}
\definecolor{taskblue}{HTML}{1B3A5C}
\definecolor{settinggreen}{HTML}{1B5C3A}
\resizebox{\textwidth}{!}{%
\begin{tabular}{l l c c c c c c}
\toprule
& \multicolumn{1}{c}{\makecell[l]{\hfill\textcolor{taskblue}{\textbf{Task} $\rightarrow$} \\ \textcolor{settinggreen}{\textbf{Eval.\ Setting} $\downarrow$}\hfill}}
& \textcolor{taskblue}{\makecell{\textbf{Gender}\\Acc(\%)$\uparrow$}} 
& \textcolor{taskblue}{\makecell{\textbf{Weight}\\MedAE$\downarrow$}} 
& \textcolor{taskblue}{\makecell{\textbf{Height}\\MedAE$\downarrow$}} 
& \textcolor{taskblue}{\makecell{\textbf{Age}\\MedAE$\downarrow$}} 
& \textcolor{taskblue}{\makecell{\textbf{Re-ID}\\Top-1 | Top-5 Acc(\%)$\uparrow$}} 
& \textcolor{taskblue}{\makecell{\textbf{Linkage}\\Acc(\%)$\uparrow$}} \\
\midrule
\multirow{2}{*}{\makecell[l]{MLP}}
& \textcolor{settinggreen}{Unseen operators}                & 79.4 & 7.4\,kg  & 5.1\,cm  & 3.2\,yr & ---             & ---    \\
& \textcolor{settinggreen}{Unseen demos of seen operators}  & 87.6 & 4.9\,kg  & 2.8\,cm  & 2.1\,yr & 85.3\, | \,95.2 & 81.7   \\
\midrule
\multirow{2}{*}{\makecell[l]{GaitGraph~\cite{teepe2021gaitgraph}}}
& \textcolor{settinggreen}{Unseen operators}                & 74.8 & 8.7\,kg  & 6.1\,cm  & 3.3\,yr & ---             & ---    \\
& \textcolor{settinggreen}{Unseen demos of seen operators}  & 83.4 & 6.9\,kg  & 5.3\,cm  & 2.7\,yr & 88.4\, | \,97.1 & 87.6   \\
\midrule
\multirow{2}{*}{\makecell[l]{SGN~\cite{zhang2020sgn}}}
& \textcolor{settinggreen}{Unseen operators}                & 78.2 & 6.9\,kg  & 4.7\,cm  & 2.5\,yr & ---             & ---    \\
& \textcolor{settinggreen}{Unseen demos of seen operators}  & 81.4 & 3.0\,kg  & 3.1\,cm  & 2.2\,yr & 80.0\, | \,90.0 & 80.1   \\
\midrule
\multirow{2}{*}{\makecell[l]{DSGCN~\cite{dsgcn}}}
& \textcolor{settinggreen}{Unseen operators}                & 79.0 & 7.1\,kg  & 4.4\,cm  & 2.2\,yr & ---             & ---    \\
& \textcolor{settinggreen}{Unseen demos of seen operators}  & 82.8 & 4.8\,kg  & 2.8\,cm  & 1.7\,yr & 95.9\, | \,98.0 & 91.1   \\
\bottomrule
\end{tabular}%
}
\end{table}

\subsection{Interpretable Feature Analysis}
\label{app:correlation-analysis}

\shortsectionBf{Feature extraction.}
\label{app:feat-extraction}
\label{app:aggregation}
Each demonstration is a Unitree G1 trajectory with 35 channels (6 root degrees of freedom and 29 joint angles) sampled at 120\,Hz.
We define nine body regions: root translation, root rotation, hip, knee, ankle, waist, shoulder, elbow, and wrist, merging the left and right channels of bilateral joints.
For each region we compute the mean angular velocity, the range of motion (maximum minus minimum angle), and the peak angular velocity, aggregating multi-axis regions with the $\ell_2$ norm, which gives 27 features per demonstration.

\begin{figure}[t]
\centering
\includegraphics[width=\linewidth]{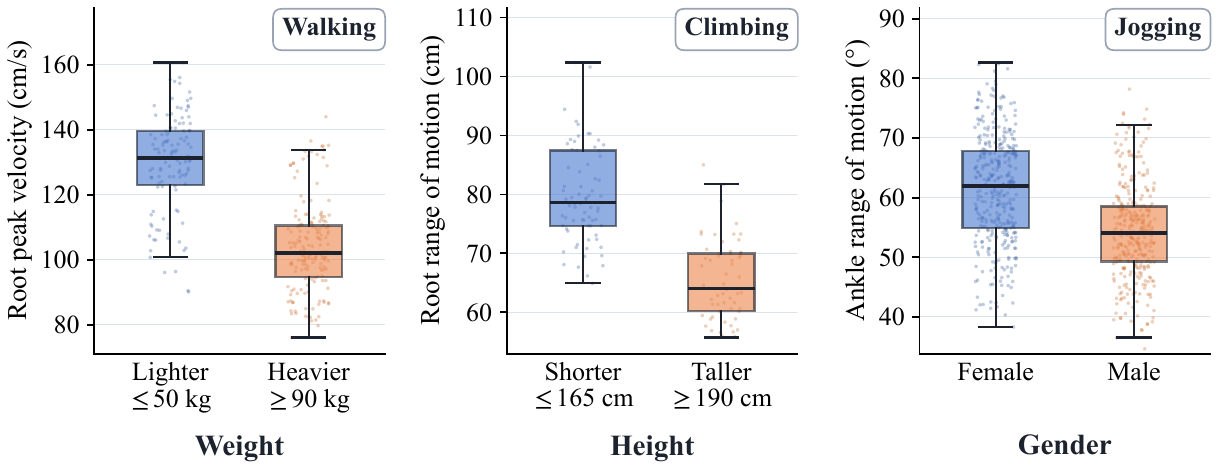}
\caption{Distributions of strongly correlated features for weight (root peak velocity, walking), height (root range of motion, climbing), and gender (ankle range of motion, jogging). Operators are grouped as lighter (${\leq}50$\,kg) vs.\ heavier (${\geq}90$\,kg), shorter (${\leq}165$\,cm) vs.\ taller (${\geq}190$\,cm), and female vs.\ male; each dot is one demonstration.}
\label{fig:boxplots-app}
\end{figure}

\shortsectionBf{Correlation analysis.}
\label{app:task-filtering}
\label{app:pearson}
\label{app:partial}
We keep activities with at least 10 demonstrations and 5 operators and, for each (activity, feature, attribute) triple, compute Pearson's $r$ across the operators who performed the activity, with gender encoded as $0$ for female and $1$ for male.
Pairs with fewer than five valid observations or near-zero variance are discarded.
Since the four attributes are correlated with one another, we also compute partial correlations.
For a feature $f$ and an attribute $A$, with $C$ the remaining three attributes, we regress both $f$ and $A$ on $[\mathbf{1}, C]$ by ordinary least squares and take Pearson's $r$ between the two residuals as $r_{\mathrm{partial}}$.
Partial correlations are computed only for activities with at least 30 operators.
\tabref{tab:partial-vs-raw} in the main text reports the mean raw and partial correlations of the most strongly correlated features for each attribute.
\figref{fig:boxplots-app} shows, for weight, height, and gender, the distribution of one of these features within a single activity, comparing operators at the two ends of each attribute.

\subsection{Details on Anonymization}
\label{app:utility_app}
\label{app:circularity}
\shortsectionBf{Method.}
A motion encoder $E_M$ and a privacy encoder $E_P$ split a trajectory into motion content and operator signature, and a shared decoder $D$ reconstructs the trajectory from both.
To anonymize a source trajectory $\mathbf{X}$, we replace its privacy embedding with that of a target trajectory: $\tilde{\mathbf{X}} = D(E_M(\mathbf{X}), E_P(\mathbf{X}_{\text{target}}))$, where $\mathbf{X}_{\text{target}}$ is the training trajectory whose operator is most distant from the source operator in standardized attribute space (age, gender, height, weight).
We train $\{E_M, E_P, D\}$ adversarially against one instance of \system per attribute, denoted $f_a$:
\begin{equation}
\mathcal{L}_{\text{anon}} = \big\| D(E_M(\mathbf{X}), E_P(\mathbf{X})) - \mathbf{X} \big\|_2^2
+ \lambda \sum_a \Big[ \mathcal{L}_a\big(f_a(E_P(\mathbf{X})), y_a\big) - \mathcal{L}_a\big(f_a(E_M(\mathbf{X})), y_a\big) \Big],
\label{eq:anon}
\end{equation}
where $y_a$ is the ground-truth value of attribute $a$ and $\mathcal{L}_a$ is cross-entropy for gender and re-identification and MSE for age, height, and weight.
Each $f_a$ is updated alternately to recover its attribute from both factors, while the encoders learn to concentrate the operator signature in $E_P$ and remove it from $E_M$.

\shortsectionBf{Physics-based tracking and motion quality (\tabref{tab:anon-physics}).}
We evaluate whether a frozen SONIC~\cite{luo2025sonic} checkpoint can track anonymized references in Isaac Lab with randomized friction and link masses.
A clip succeeds if the robot tracks the reference to completion without exceeding SONIC's termination thresholds.
Overall success drops from $91.8\%$ to $72.3\%$, with the drop varying across activity categories.
Anonymized trajectories also have lower mean angular acceleration and jerk than the originals (\tabref{tab:anon-combined}), and self-collisions occur in $1.6\%$ of frames, against $17.6\%$ for the originals.

\begin{table}[t]
\centering
\small
\caption{\textbf{SONIC tracking success on anonymized trajectories.}
  Whole-body tracking success on the six highest-volume BONES-SEED categories
  (frozen checkpoint, Isaac Lab, randomized dynamics).}
\label{tab:anon-physics}
\setlength{\tabcolsep}{5pt}
\renewcommand{\arraystretch}{1.15}
\begin{tabular}{l cc c}
\toprule
& Original & Anonymized & $\Delta$ (pp) \\
\midrule
\multicolumn{4}{l}{\textit{SONIC tracking success (\%)$\uparrow$}} \\
\quad Gestures                & 98.8 & 93.4 & $-$5.4  \\
\quad Basic locomotion styles & 99.2 & 86.6 & $-$12.6 \\
\quad Object interaction      & 93.7 & 75.4 & $-$18.3 \\
\quad Baseline                & 71.4 & 52.9 & $-$18.5 \\
\quad Basic locomotion neutral& 91.1 & 70.3 & $-$20.8 \\
\quad Object manipulation     & 96.4 & 55.4 & $-$41.0 \\
\cmidrule(lr){2-4}
\quad Overall                 & 91.8 & 72.3 & $-$19.5 \\
\bottomrule
\end{tabular}
\end{table}

\shortsectionBf{Policy equity across the operator distribution (\tabref{tab:bc-equity}).}
We train BC-RNN and BC-Transformer from robomimic~\cite{robomimic2021} separately on original and anonymized trajectories.
The policy observes the robot's current joint angles and predicts the joint-angle change for the next frame; at evaluation it starts from an unseen operator's initial pose and is rolled out autoregressively, and a rollout succeeds if it stays within a tolerance of the reference.
We compare success on operators in the middle $90\%$ of each attribute with those in the bottom and top $5\%$.
Anonymization narrows this gap for every attribute and both architectures, for example from $+9.9$ to $+2.4$\,pp for height with BC-Transformer. A smaller gap does not imply uniform improvements: BC-Transformer weight-tail success decreases from $65.1\%$ to $63.7\%$, and middle-group success decreases for every attribute and both architectures.

\begin{table}[t]
\centering
\small
\caption{\textbf{Behavioral cloning equity across the operator distribution.}
  Success rate (\%) for operators in the middle $90\%$ vs.\ the bottom/top
  $5\%$ tails of each attribute. \emph{Gap} = middle $-$ mean of tails;
  lower is more equitable.}
\label{tab:bc-equity}
\setlength{\tabcolsep}{4pt}
\renewcommand{\arraystretch}{1.15}
\begin{tabular}{l l ccc ccc ccc}
\toprule
& & \multicolumn{3}{c}{\textbf{Age}}
  & \multicolumn{3}{c}{\textbf{Height}}
  & \multicolumn{3}{c}{\textbf{Weight}} \\
\cmidrule(lr){3-5} \cmidrule(lr){6-8} \cmidrule(lr){9-11}
Architecture & Trained on
  & Tails & Mid & Gap
  & Tails & Mid & Gap
  & Tails & Mid & Gap \\
\midrule
\multirow{2}{*}{BC-RNN}
  & original    & 30.0 & 49.6 & {+19.6} & 35.1 & 45.8 & {+10.7} & 35.7 & 45.3 & {+9.6} \\
  & anonymized  & 32.4 & 43.5 & {+11.1} & 36.4 & 41.5 & {+5.1}  & 38.9 & 40.5 & {+1.6} \\
\midrule
\multirow{2}{*}{BC-Trans.}
  & original    & 56.6 & 74.0 & {+17.4} & 60.8 & 70.7 & {+9.9}  & 65.1 & 69.2 & {+4.1} \\
  & anonymized  & 59.1 & 70.4 & {+11.3} & 65.2 & 67.6 & {+2.4}  & 63.7 & 66.4 & {+2.7} \\
\bottomrule
\end{tabular}
\\[4pt]
{\footnotesize \textit{Tails} = mean of bottom-$5\%$ and top-$5\%$ success rates.}
\end{table}

\subsection{Operator Survey Protocol}
\label{app:survey}

We conducted an anonymous online survey on Prolific.
Participants first read a scenario in which their everyday activities are recorded, mapped onto a robot body, and the resulting robot motion recording is shared publicly for robot learning research; they then answered Q1--Q5, read a disclosure that retargeted robot recordings can reveal a person's age, gender, height, weight, and identity, and answered Q6--Q9.
The survey also included one attention-check item.

\begin{enumerate}[label=\textbf{Q\arabic*.}, leftmargin=2.2em, itemsep=1pt]
  \item How willing would you be to take part in a program like this, contributing recordings of your everyday activities, where your robot motion recording is then shared publicly? \textit{(Extremely willing / Somewhat willing / Unsure / Somewhat unwilling / Not willing at all)}
  \item Please describe the reason for your answer above. \textit{(free text)}
  \item What do you think can be learned from a shared robot motion recording? \textit{(free text)}
  \item How likely is it that a robot motion recording could reveal a person's personal characteristics, such as their age, gender, height, or weight? \textit{(Very likely / Likely / Unsure / Unlikely / Very unlikely)}
  \item In the scenario, your movements are changed to fit the robot's body before the recording is shared. How much do you think this hides who you are? \textit{(Completely / A lot / Somewhat / A little / Not at all)}
  \item Knowing what you just read, how willing would you be to take part in a program like this, contributing recordings of your everyday activities, where your robot motion recording is then shared publicly? \textit{(same scale as Q1)}
  \item Please describe the reason for your answer above. \textit{(free text)}
  \item How would each of the following change your willingness to take part in the program? \textit{(Much more willing / Somewhat more willing / No change / Somewhat less willing / Much less willing)}
  \begin{itemize}[leftmargin=1.2em, itemsep=0pt]
    \item Being paid more
    \item Being able to have your data deleted later
    \item Being told each time a company or researcher uses your data
    \item Knowing your identity and personal characteristics cannot be recovered from the recording
    \item Being able to limit who can access the data (for example, approved researchers only)
    \item Being able to choose what your data is used for (for example, academic research only)
    \item A guarantee that your data will not be sold or shared with other companies
  \end{itemize}
  \item Is there anything else (not listed above) that would make you more or less willing to take part? \textit{(free text)}
\end{enumerate}

\clearpage

\end{document}